\documentclass[11pt,a4paper,logo,copyright,nonumbering]{deepseek}
\usepackage[numbers,sort&compress,round]{natbib}
\usepackage{dblfloatfix}
\usepackage{xspace}
\usepackage{subcaption}
\usepackage{setspace}
\usepackage{multirow}
\usepackage{longtable}
\usepackage{listings}
\usepackage{tikz}
\usetikzlibrary{arrows.meta,positioning,fit,backgrounds,calc}
\usepackage{tcolorbox}
\tcbuselibrary{breakable,skins}
\definecolor{HDblue}{HTML}{245B83}
\definecolor{HDteal}{HTML}{277B72}
\definecolor{HDlightblue}{HTML}{EDF4FA}
\definecolor{HDlightteal}{HTML}{ECF6F2}
\definecolor{HDgray}{HTML}{4D5662}
\definecolor{HDlightgray}{HTML}{F5F6F8}
\newcommand{\HDVideo}{HiDream-O1-Video\xspace}
\newcommand{\APIWorld}{HiDream-A1\xspace}
\newcommand{\APIBench}{API World Bench\xspace}
\newcommand{\Uit}{Unified Transformer (UiT)\xspace}
\newcommand{\Execute}{\operatorname{Execute}}
\newcommand{\Render}{\operatorname{Render}_{\mathrm{sem}}}

\newcommand{\Agent}{\operatorname{Agent}}
\newcommand{\E}{\mathbb{E}}
\newtcolorbox{technicalnote}[1][]{colback=HDlightblue,colframe=HDblue,boxrule=0.5pt,arc=1.5mm,left=2mm,right=2mm,top=1mm,bottom=1mm,fonttitle=\bfseries,title=#1,breakable}
\tikzset{hdnode/.style={draw=HDblue,fill=HDlightblue,rounded corners=2pt,align=center,font=\sffamily\small,execute at begin node={\hyphenpenalty=10000\relax\exhyphenpenalty=10000\relax},inner sep=5pt},worldnode/.style={hdnode,draw=HDteal,fill=HDlightteal},hdarrow/.style={-{Latex[length=2mm]},thick,draw=HDgray},hdlabel/.style={font=\sffamily\scriptsize,align=center,text=HDgray}}
\lstdefinestyle{hdcode}{basicstyle=\ttfamily\footnotesize,breaklines=true,frame=single,rulecolor=\color{HDblue!35},backgroundcolor=\color{HDlightgray},columns=fullflexible,keepspaces=true,showstringspaces=false,captionpos=b,xleftmargin=2pt,xrightmargin=2pt}
\hypersetup{colorlinks=true,linkcolor=HDblue,citecolor=HDblue,urlcolor=HDblue,pdftitle={HiDream Video: Advancing Physical and Causal Intelligence from Native Generation to Agentic, Programmable, and Interactive Worlds},pdfauthor={HiDream.ai}}
\renewcommand{\today}{}

\renewcommand{\internalonly}{HiDream.ai. Internal Only.}
\title{\centering HiDream Video: Advancing Physical and Causal Intelligence\\from Native Generation to\\Agentic, Programmable, and Interactive Worlds}
\author{HiDream.ai}
\begin{abstract}
Video-generation intelligence depends not only on visual fidelity, but on faithful physical dynamics and causal consequences. This report introduces a series of HiDream Video models, namely \textbf{HiDream-O1-Video} and \textbf{HiDream-A1}, as complementary paths toward this objective. HiDream-O1-Video develops learned event coherence through multi-level causal binding at the levels of structure, distribution, and preference: event orchestration, native text--video--audio generation under synchronized audiovisual supervision, and diffusion reinforcement learning with multimodal rewards. It supports content-adaptive 5--20-second generation at 1080p and ranks first on the VBench leaderboard with a Total Score of 89.74. In Artificial Analysis's Image-to-Video arena, HiDream-O1-Video-1.1 ranks fourth without audio (1131 Elo) and ninth with audio (1129 Elo). HiDream-A1 extends the same objective to agentic, programmable, and interactive worlds.
A coding agent constructs executable environments, and modify entity states, physical parameters, and behavior rules. Successive interventions update a persistent world state.
Semantic rollouts guide video diffusion, while entity-grounded World Memory supports visual continuity.
We specifically construct a new \textbf{API World Bench} to evaluate physical consistency, causal response, and counterfactual behavior in video generation across 38 task families and 1,064 episodes.
On this benchmark, HiDream-O1-Video achieves 62.4 overall, the highest among the listed pure-video generators, while HiDream-A1 reaches 82.7. This clear performance gap connects strong native generation to the further capability afforded by explicit mechanisms and retained world state. Together, the families advance video-generation intelligence by strengthening the correspondence between physical causes, evolving consequences, and generated observations. We release the API World Bench and HiDream-A1 to facilitate future research: https://github.com/HiDream-ai/API-World.
\end{abstract}
\begin{document}
\maketitle
\begin{figure}[!ht]
\vspace{-0.13in}
\centering
\captionsetup{font=small}
\includegraphics[width=0.8\linewidth]{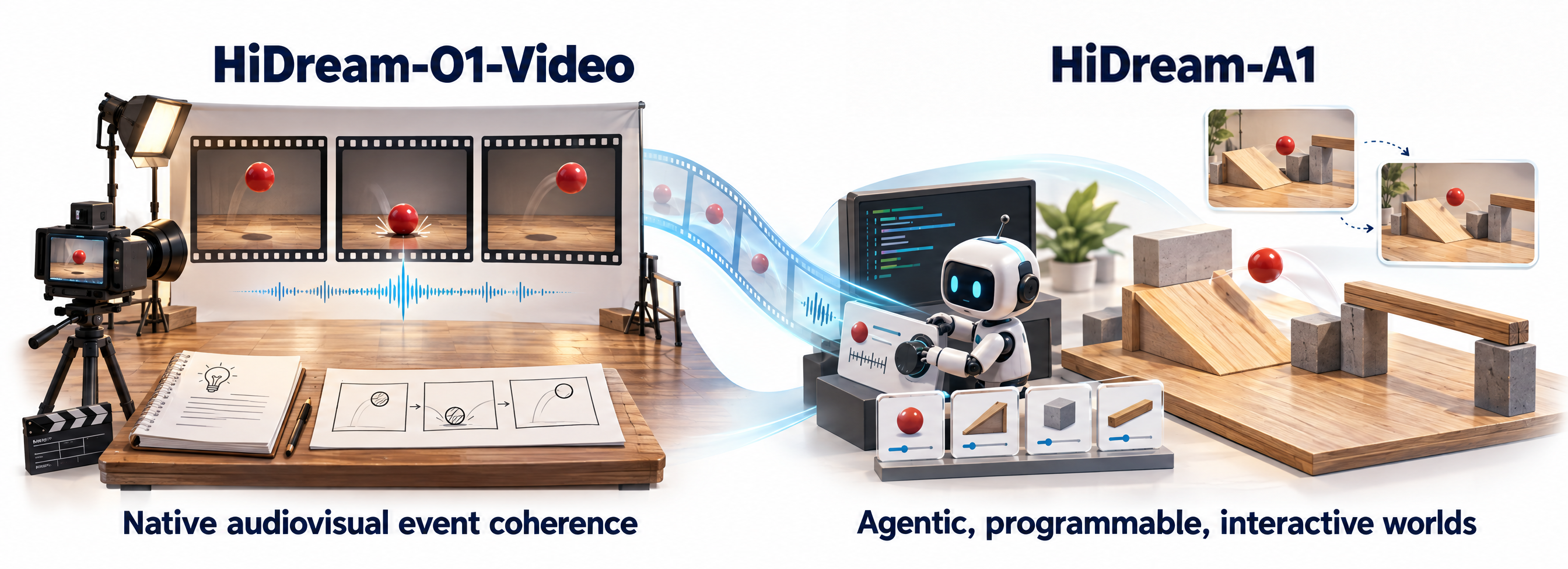}
\vspace{-0.2in}
\caption{Two complementary conceptual expressions of video-generation intelligence in HiDream Video family: native audiovisual event coherence in HiDream-O1-Video, and agentic control over programmable, interactive worlds in HiDream-A1.}
\vspace{-0.22in}
\label{fig:evolution}
\end{figure}
\clearpage
\begingroup
\small
\setlength{\parskip}{0pt}
\begin{spacing}{0.86}
\tableofcontents
\end{spacing}
\endgroup
\clearpage
\begin{flushright}
\begin{minipage}{0.82\linewidth}
\raggedleft
\normalsize\itshape
``What I cannot create, I do not understand.''
\par\vspace{0.4em}
\small\upshape
--- Richard P. Feynman, \href{https://digital.archives.caltech.edu/collections/Images/1.10-29/}{1988}
\end{minipage}
\end{flushright}
\vspace{0.6em}

\section{Introduction}
\label{sec:introduction}

The intelligence of a video generation model is not determined by how many pixels it produces or how long its outputs last. A model may synthesize sharp frames and smooth motion while depicting an object that remains suspended after losing support, a collision without a consequence, or a sound without a corresponding event. Such errors are not merely defects in appearance: they reveal a failure to generate the physical and causal structure of a changing~world.

In this report, we define the \emph{intelligence level of a video generation model} operationally through its ability to generate physically consistent dynamics and causally faithful consequences of instructions, actions, and interventions. Physical consistency concerns whether motion and interactions follow the applicable laws and constraints. Causal faithfulness concerns whether events produce appropriate subsequent changes, with their dependencies and temporal order preserved. This provides a common objective for \HDVideo and \APIWorld, not a universal numerical intelligence scale.

\begin{figure}[!htbp]
\centering
\includegraphics[width=\linewidth]{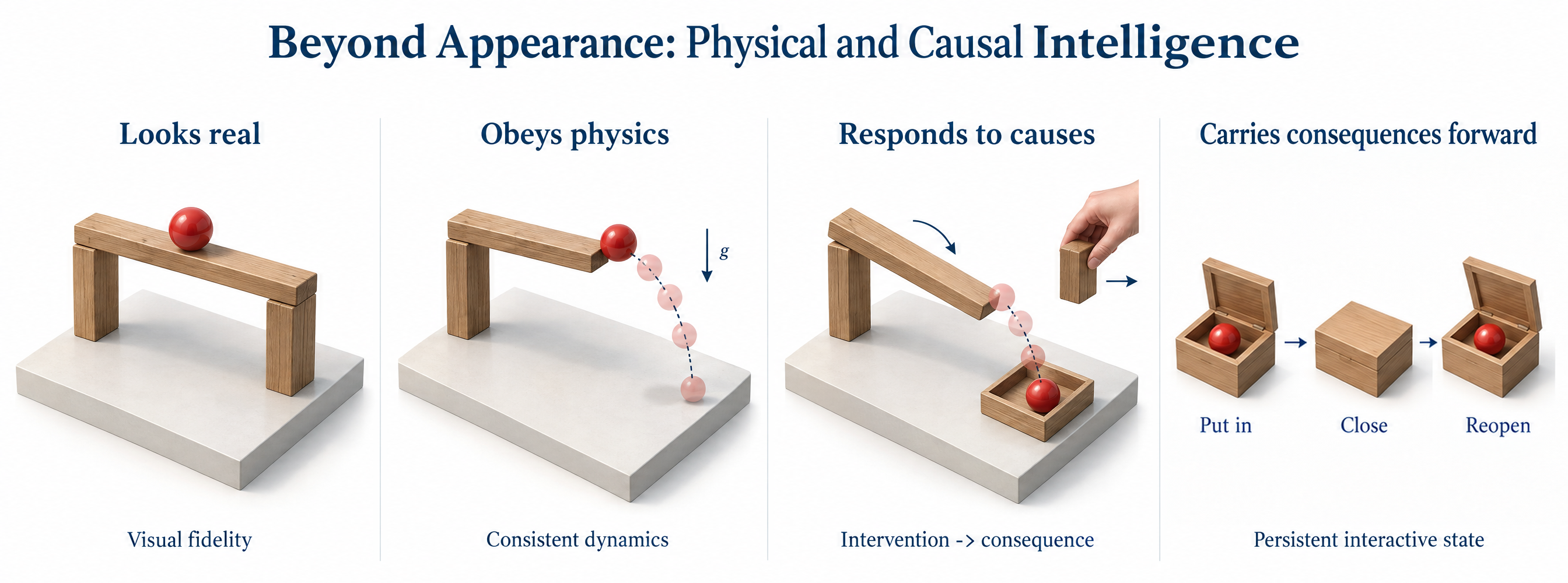}
\caption{From convincing appearance to physical motion, intervention response, and retained state when a box is closed and reopened. This conceptual illustration shows complementary capability requirements.}
\label{fig:video_intelligence}
\end{figure}

Figure~\ref{fig:video_intelligence} makes the distinction concrete. A realistic ball establishes appearance, while its motion must follow the applicable dynamics. Removing a support should cause the beam to fall and change the ball's motion. The fourth panel shows a red ball placed inside a box, followed by closing and reopening the lid. The ball remains inside when the box is reopened, illustrating that an earlier change is retained even while the object is hidden from view.

These requirements become progressively stronger with the events a model must represent. A thrown object should evolve consistently through flight and contact; removing its support should change what happens next; changing a physical parameter should change its trajectory. Audio should agree with the event that causes it. A later instruction should act on the state established by earlier actions, rather than replace their consequences with an unrelated scene.

Diffusion models and transformer-based generators have advanced detailed visual synthesis \cite{ho2020denoising,peebles2023dit,cai2025hidream,cai2026hidream,yao2025denoising}, while learned world models connect generated observations to interaction and planning \cite{ha2018worldmodels,bruce2024genie}. As generation quality improves, the question shifts from whether a scene looks convincing to whether its evolution makes sense under the requested conditions.

Visual fidelity remains essential, but it is not sufficient. Fidelity determines how well an event is depicted; physical and causal intelligence determines whether the depicted event is the right one. A plausible trajectory can still ignore a causal prerequisite, while a correct engine trajectory is insufficient if rendering changes its motion or consequences. The target is the generated sequence as a whole: realistic observations faithful to the intended mechanisms.

Here we introduce the family of our HiDream Video models, which paves two complementary paths to the same intelligence objective:

(1) \HDVideo advances this objective through native omnimodal generation. It pursues physical and causal coherence as multi-level causal binding of the generated audiovisual event. Structure-level binding is achieved by orchestrating cause--effect dependencies into a structured plan that organizes characters, actions, timing, viewpoint, and sound. Distribution-level binding is realized by joint text--video--audio modeling under synchronized audiovisual supervision. Preference-level binding is enforced by diffusion reinforcement learning with multimodal rewards that align generation with perceptual quality and physical plausibility. This native pathway strengthens the coherence of physical interactions and their audiovisual consequences within the generation process.

(2) \APIWorld extends the same objective to \emph{agentic, programmable, and interactive worlds}. It is agentic because a coding agent interprets instructions and constructs and operates the world through executable programs. It is programmable because entity states, physical parameters, and behavior rules can be directly defined and modified through code, rather than controlled solely through visual conditioning. It is interactive because successive instructions act on a retained world, allowing new interventions to build on earlier consequences. Semantic rollouts condition a video diffusion renderer that depicts world evolution, while entity-grounded memory supports recognizable appearances across interactions.

These roles are complementary: the agent translates intent into world-level operations, programmability makes mechanisms addressable, and persistence carries their consequences into later interaction. A programmable scene alone is not enough; the system must bridge natural-language intent to executable changes and maintain a world that can be acted upon again. Generated video remains the interface to its evolving consequences.

The progression from native generation to world modeling is therefore a deepening of video-generation intelligence. \HDVideo learns coherent physical and causal events; \APIWorld makes their mechanisms agent-accessible and programmable, and their evolution interactive. Both paths seek better video by extending what generation can represent, control, and preserve over time.

\Needspace{25\baselineskip}
To the best of our knowledge, HiDream Video is among the first efforts to present native omnimodal generation and agentic, programmable, and interactive world modeling within a common physical--causal intelligence framework, combining (i) learned audiovisual event coherence and (ii) executable world grounding with semantic-conditioned diffusion rendering and entity-grounded memory.

In summary, the main contributions of this work are highlighted as follows:
\begin{itemize}
  \item \textbf{A native omnimodal model.} We present \HDVideo's multi-level causal binding of generated audiovisual events---structure-level event orchestration, distribution-level native joint modeling under synchronized audiovisual supervision, and preference-level multimodal reward alignment---to improve perceptual fidelity and the physical and causal coherence of generated events.
  \item \textbf{An agentic, programmable, and interactive world model.} We present \APIWorld's language-to-program control of programmable, persistent worlds, coupled with a semantic-conditioned diffusion renderer and entity-grounded memory that connect executable consequences to generated observations across successive instructions.
  \item \textbf{API World Bench for physical and causal behavior.} We specifically construct API World Bench as comprehensive evaluation dataset spanning 38 task families, 1,064 episodes, and seven categories. It probes instructed dynamics, causal response, and counterfactual behavior in video generation under a common protocol.
  \item \textbf{Strong video quality, human preference, and behavioral performance.} \HDVideo achieves 89.74 on VBench, ranking first in the leaderboard. HiDream-O1-Video-1.1 ranks fourth on the Artificial Analysis Image-to-Video leaderboard without audio (1131 Elo) and ninth on the corresponding leaderboard with audio (1129 Elo). On API World Bench, HiDream-O1-Video scores 62.4, the best listed pure-video result, while HiDream-A1 reaches 82.7: a 20.3-point gap supporting further world-grounded progress. On Physics-IQ Verified, HiDream-A1 achieves $56.09 \pm 0.44$. With best-of-eight selection (BoN-8), it reaches 57.29, the highest score among the compared configurations.
\end{itemize}

\section{Physical and Causal Intelligence in Video Generation}
\label{sec:formulation}

\subsection{A Shared Physical--Causal Objective}

\begin{figure}[!htbp]
\centering
\includegraphics[width=\linewidth]{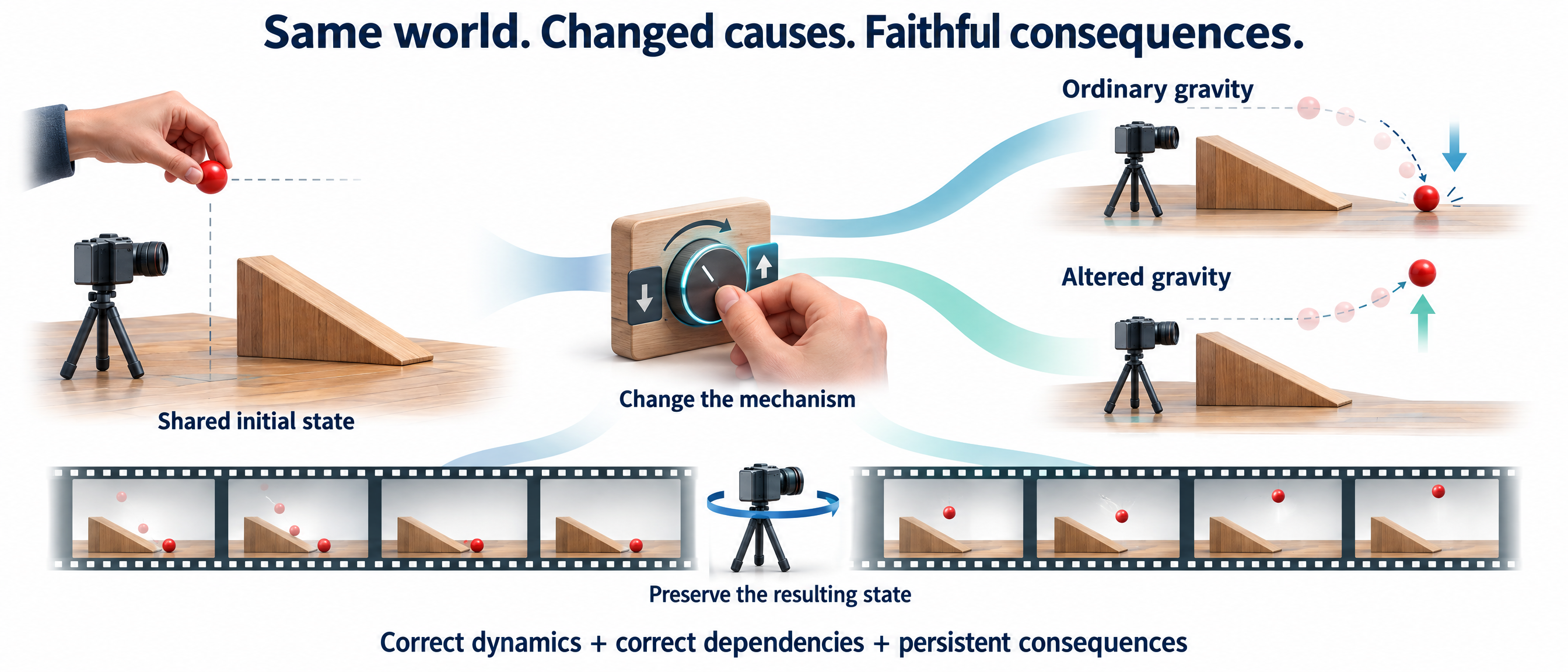}
\caption{Changing a configured mechanism changes the appropriate trajectory; subsequent observations should preserve its consequences.}
\label{fig:physical_causal_objective}
\end{figure}

Let $q$ denote an instruction and $c$ the available multimodal context. Generation should produce a video $V$ whose dynamics satisfy the specified physical constraints, whose actions preserve causal prerequisites and temporal order, and whose consequences remain consistent under later observations and instructions. Counterfactual physics means fidelity to the \emph{configured} world: changing gravity or another mechanism should change the rollout accordingly, rather than force familiar everyday dynamics. Figure~\ref{fig:physical_causal_objective} illustrates why plausible appearance alone cannot establish correct intervention response or persistent consequences.

\subsection{Native Omnimodal Coherence}

For \HDVideo, let $\pi$ be a structured event plan, $d$ its duration, and $A$ the generated audio. An explanatory factorization is
\begin{equation}
 p(V,A,\pi,d\mid q,c)
 =p(\pi,d\mid q,c)\,p(V,A\mid\pi,d,c).
 \label{eq:video_factorization}
\end{equation}
Planning organizes entities, actions, timing, viewpoints, and sound; joint generation realizes their audiovisual consequences. Physical and causal coherence requires compatible motion and dependencies, including agreement between visible events and their sound. Native multimodal coordination and reward alignment pursue this learned coherence without assuming an exposed engine state. Equation~\eqref{eq:video_factorization} summarizes planning and realization, not an undisclosed planning head or training loss.

\subsection{Executable and Interactive World Grounding}

For \APIWorld, at the $n$-th interaction, the coding agent maps instruction $q_n$ and retained world state $W_n$ to an executable program $P_n$, then executes $P_n$ based on the current world state to obtain the evolved world $W_{n+1}$ with the interactive instruction $q_n$:
\begin{align}
 P_n &= \Agent(q_n,W_n), \label{eq:program}\\
 W_{n+1} &= \Execute(W_n,P_n). \label{eq:execute}
\end{align}
Execution includes API-mediated edits and evolution under configured physical and behavioral mechanisms. As the scene state $W_n(\tau)$ and camera state $C_n(\tau)$ evolve over time $\tau$, the semantic rollout $S_n$ provides temporal and semantic guidance for video generation:
\begin{align}
 S_n &= \{\Render(W_n(\tau_l),C_n(\tau_l))\}_{l=1}^{L}, \label{eq:semrollout}\\
 V_n &\sim p_{\theta,\phi}(V_n\mid S_n,T_n,B_n,r_n), \label{eq:api_render}
\end{align}
Here $T_n$ and $B_n$ are retrieved object and background references, $r_n$ is the rendering prompt, $\theta$ denotes the video backbone, and $\phi$ the semantic control branch. Entity-grounded memory supports appearance continuity; retained engine state preserves executable consequences. The next instruction $q_{n+1}$ acts on $W_{n+1}$ rather than a newly initialized scene. Thus agentic interpretation, programmability, and interactivity jointly connect intent to continuing world evolution. The renderer must faithfully depict execution: correct simulation alone is insufficient. Native generation learns event coherence, while world grounding makes mechanisms addressable and persistent; both serve the same end-to-end physical--causal objective.

\section{HiDream-O1-Video: Native Modeling for Physical and Causal Coherence}
\label{sec:video}

\HDVideo advances video-generation intelligence by making physical interactions and their consequences central to the generation of an audiovisual event. Its supports text, image, and video inputs and produces 1080p sequences with content-adaptive durations between 5 and 20 seconds. Resolution and duration describe its output envelope; the intelligence objective concerns whether the generated dynamics and causal relationships remain coherent.

We attribute this coherence to \emph{multi-level causal binding}: the generated audiovisual event must bind causes to consequences at the levels of \emph{structure}, \emph{distribution}, and \emph{preference}. Structure-level binding is achieved by orchestrating cause--effect dependencies before synthesis. Distribution-level binding is realized by native text--video--audio generation under synchronized audiovisual supervision. Preference-level binding is enforced by diffusion reinforcement learning with multimodal rewards that transfer event-level judgment into the generator. The family is designed to incorporate physical regularities including gravity, inertia, collision responses, deformation, material behavior, lighting, and spatial continuity; the three binding levels pursue these regularities jointly rather than as isolated production features. In implementation order, the recipe orchestrates the requested interaction, realizes it through joint audiovisual generation, and reinforces agreement through multimodal rewards.

\begin{figure}[t]
\centering
\includegraphics[width=\linewidth]{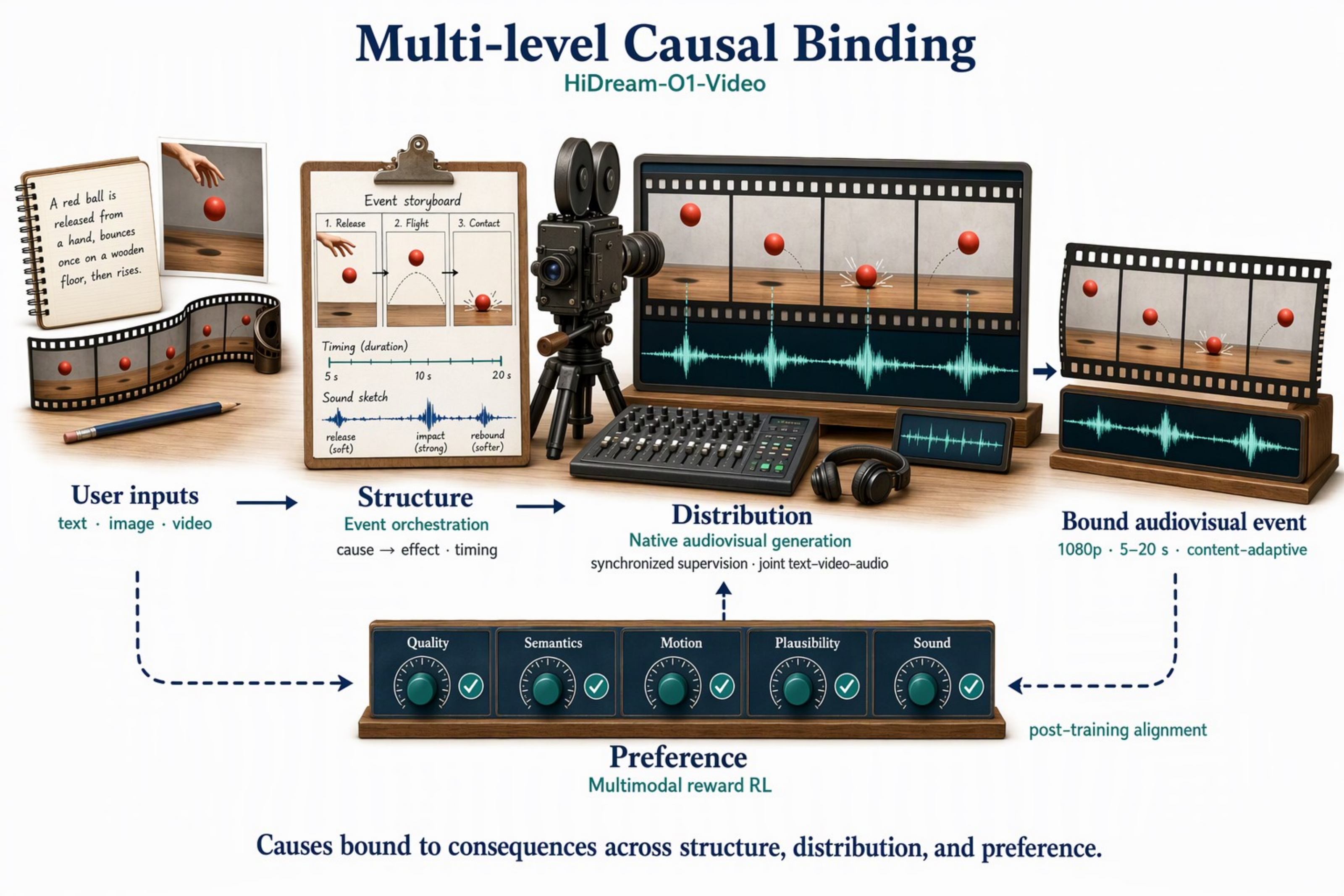}
\caption{Multi-level causal binding in HiDream-O1-Video. Structure-level event orchestration organizes cause--effect dependencies and timing; distribution-level native audiovisual generation realizes the event under synchronized supervision; preference-level multimodal reward RL provides dashed post-training alignment back to generation.}
\label{fig:video_pipeline}
\end{figure}

\subsection{Structure-Level Binding: Orchestrating Physical Interactions and Causal Event Structure}

A request for a dynamic scene typically specifies entities that act, states that change, and consequences that should follow. An apple must be released before it travels through the air and be caught before it is held still. A collision sound should correspond to contact rather than precede or outlast an unrelated motion. Errors in these dependencies are failures to implement the intended event.

\HDVideo performs event orchestration before generation. Informal instructions are converted into a structured plan with fields for shot duration, scene location, visual content, first-frame constraints, present characters, actions and expressions, framing and composition, camera movement and focal length, dialogue, and background sound. Together, these fields encode the conditions under which physical interactions and audiovisual consequences should occur, binding causal prerequisites and temporal order at the structural level.

The contribution of orchestration is to resolve dependencies before synthesis. Character actions influence object motion; object interactions determine which visible changes and sound events should occur; camera choices determine when those changes can be observed. The plan makes these relationships more coherent than an unstructured collection of descriptions. It is not an executable physical simulation, but it supplies a structurally consistent target for learned physical and causal generation.

Temporal structure belongs to the same binding level. A generator can preserve plausible individual frames while stretching an action into unsupported slow motion or continuing it beyond completion. \HDVideo incorporates duration selection into narrative planning within its 5--20-second range, allowing the event's progression to influence the output length. The apple example requests a throw, a catch with the other hand, and a subsequent two-second stationary hold. The relevant target is the ordered physical process, followed by the instructed state. Content-adaptive planning lets duration serve that process rather than forcing it to occupy a fixed window, linking instruction following to physical timing and causal completion.

\subsection{Distribution-Level Binding: Synchronized Audiovisual Supervision}

Structure alone does not realize an event. Distribution-level binding concerns whether physical interactions and cross-modal consequences are absorbed into the generative distribution under synchronized audiovisual supervision. The family is built on HiDream's \Uit foundation and is designed for unified text, video, and audio representation. Its native joint modeling allows semantic intent, visual dynamics, and sound to constrain the same generated event, rather than treating sound as a separate addition after visual synthesis.

This coupling is especially relevant to causality across modalities. Synchronized audiovisual supervision exposes regularities such as the correspondence between contact and impact sound, between spoken utterance and performance, and between environmental sound and an evolving scene. A visible impact and its audible consequence should agree about what occurred and when. These are not only synchronization requirements: a sequence that associates a sound with the wrong action depicts an incorrect relationship between an event and its consequence. Joint modeling brings their physical timing into a common generation process so that such regularities can bind causes to consequences in \(p(V,A\mid\pi,d,c)\).

Physical response is likewise a distributional property. In the thread-and-needle example, the response includes the tension, direction, and deformation of a flexible thread under hand motion. Visual sharpness reveals the material; physically coherent response reveals whether the event makes sense. Under synchronized audiovisual supervision, the model's design connects material appearance to motion and interaction rather than optimizing them as unrelated properties. The bouncing-ball example illustrates the cross-modal side of the same objective: visible impacts and their sounds remain aligned as the bounces evolve, demonstrating qualitative distribution-level event coherence.

\subsection{Preference-Level Binding: Multimodal Reward Alignment}

Even with structured plans and a jointly trained audiovisual generator, individual samples may remain locally convincing while violating the intended event. Preference-level binding addresses this gap during post-training: \HDVideo uses diffusion reinforcement learning with a multimodal reward model aligned with human perception. Visual quality, semantics, motion, physical plausibility, and sound form complementary reward dimensions. Evaluating these properties together supports causal binding because a successful event requires their relationships to be consistent.

At a conceptual level, reward alignment encourages higher-utility generated sequences:
\begin{equation}
 J(\theta)=\E_{(V,A)\sim p_\theta(\cdot\mid\pi,c)}
 \left[R(V,A;\pi,c)\right].
 \label{eq:reward_view}
\end{equation}
Equation~\eqref{eq:reward_view} provides a conceptual view of event-level utility under reward-based post-training. In the multi-level binding view, the reward transfers event-level judgment into the generator, reinforcing preference for physically and causally coherent realizations of the orchestrated plan.

The methodological connection is that quality is judged over the intended event, from local details to global audiovisual coherence. A sharp image does not resolve a physically incompatible action, and a convincing sound does not resolve an incorrect event association. Multimodal alignment is designed to improve their joint consistency. In the report's terminology, these are dimensions of video-generation intelligence rather than only dimensions of perceptual polish.

\subsection{From Learned Causal Binding to Agentic World Interaction}

\HDVideo develops physical and causal capabilities within the generative process by binding causes to consequences at three levels: event orchestration organizes structure, native joint modeling under synchronized audiovisual supervision shapes the generative distribution, and multimodal reward alignment reinforces preference for coherent events. Its released demonstrations provide evidence for these learned behaviors, while its broader physical and counterfactual reliability remains a question for controlled evaluation.

\APIWorld deepens the same objective through agentic, programmable, and interactive world modeling. A coding agent turns instructions into world-level operations; object state, physical parameters, and intervention logic become executable components; successive interactions preserve and extend the resulting evolution. Video synthesis makes those consequences observable, while memory supports continuity across rounds. The progression is from learned multi-level causal binding of audiovisual events to an agent-accessible world that can be programmed and acted upon repeatedly, rather than from appearance alone to an unrelated intelligence objective.

\section{HiDream-A1 (HiDream-API-World): Agentic, Programmable, and\\ Interactive World Modeling}
\label{sec:world}

\APIWorld grounds video generation in executable programs and a persistent virtual world. A coding agent constructs and operates the environment, a semantic-guided video renderer turns its evolution into realistic observations, and World Memory retains appearance evidence across interactions. This route complements \HDVideo's native learned audiovisual coordination: it makes the mechanisms producing an event explicitly editable, rather than relying exclusively on their implicit representation in a generator.

\begin{figure}[t]
\centering
\includegraphics[width=1\linewidth]{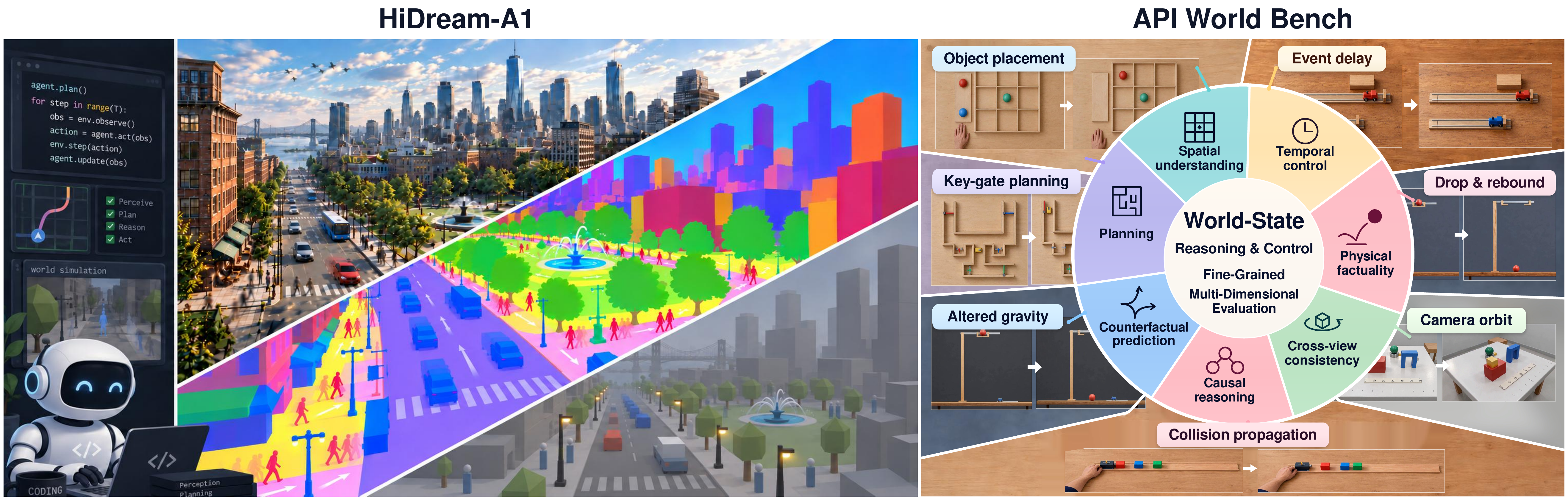}
\caption{Overview of \APIWorld and \APIBench. Left: agent-constructed executable worlds connect simulated structure to realistic video observations. Right: representative tasks probe world-state reasoning, physical dynamics, causal interactions, and control.}
\label{fig:source_overview}
\end{figure}

\begin{figure}[t]
\centering
\includegraphics[width=1\linewidth]{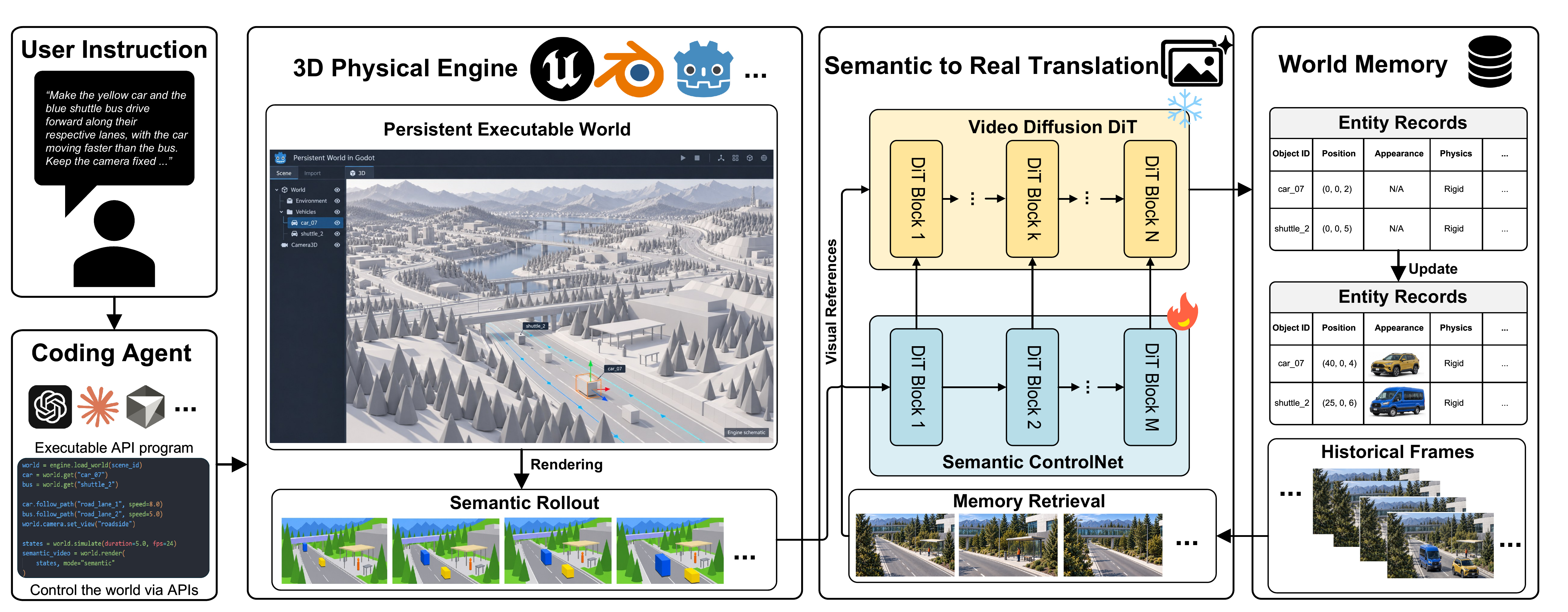}
\caption{Architecture of \APIWorld. A coding agent constructs and operates an executable physical environment; semantic rollouts guide video diffusion; persistent entity records, appearance references, and historical frames support World Memory across interactions.}
\label{fig:world_pipeline}
\end{figure}

The architecture is \emph{agentic} in its interpretation of instructions and construction of programs, \emph{programmable} in its engine-mediated control of entities and mechanisms, and \emph{interactive} in its successive interventions on a retained world. These properties form a continuing instruction--execution--observation loop. Figure~\ref{fig:source_overview} places this architecture alongside \APIBench, while Figure~\ref{fig:world_pipeline} shows the separation between executable evolution, visual realization, and memory.

\subsection{Agent-Driven Virtual-World Simulation}
\label{sec:world_simulation}

\paragraph{Constructing the executable substrate.}
Given an initial description $q_1$, we use the accompanying first frame, when available, as the reference image $I_1$. If no first frame is provided, we generate the reference image from the instruction with a text-to-image model. Conditioned on both the instruction and the reference image, the coding agent generates an executable program $P_1$ that invokes a virtual engine, such as Godot. Initialization starts from the default empty engine world:
\begin{equation}
 W_0=\varnothing_{\mathrm{engine}},\qquad
 W_1=\Execute(W_0,P_1, I_1).
 \label{eq:world_initialization}
\end{equation}
Here $\varnothing_{\mathrm{engine}}$ denotes an unpopulated environment, not the absence of an engine or its simulation facilities. The program builds coarse scene geometry, creates and arranges entities, and configures physical properties, internal states, and behavior scripts. The substrate need not contain photorealistic assets: its purpose is to establish the geometry and executable mechanisms governing the requested scene.

A world state specifies which entities exist, their geometry and spatial arrangement, their physical properties, and their internal and behavioral states. Persistent entity IDs provide addressable identity across later edits. Geometry determines contact and spatial configuration; physical properties affect simulated motion; internal variables and behavior scripts implement state-dependent interactions. Together, engine dynamics and executable scripts govern transitions between consecutive states. The maintained world is therefore a temporally evolving configuration, not simply a static layout whose motion is left for the video generator to invent.

\paragraph{Intervening in a retained world.}
After initialization, an instruction acts on the current world through the program-generation and execution operators in Eqs.~\eqref{eq:program}--\eqref{eq:execute}. The agent accesses entities through persistent identifiers, modifies attributes and relations, and configures their behavior scripts. Execution includes both API-mediated edits and the progression of the resulting dynamics. The evolved world $W_{n+1}$ is retained for subsequent instructions, so later actions can depend on earlier configurations and consequences rather than reconstructing a new environment from the latest image.

This distinction matters for process-level requests. Placing one object relative to another requires preserving the relevant identities and relation; removing a support changes the mechanism sustaining an object; a multi-step interaction requires the implemented prerequisites to precede its outcome. Programmability makes these requirements expressible in scene state and executable logic. It does not reduce an instruction to a desired final picture: the intervening actions and their consequences remain part of the evolution that must be rendered.

\paragraph{Observation-independent evolution and configured rules.}
Camera visibility controls observation, not existence or simulation. An off-camera entity remains in the engine and can continue to move or interact under active dynamics and scripts. When the camera returns, its state should reflect that intervening evolution. For example, a person moving a chair toward a wall need not stop because the camera pans away. The engine's persistent configuration supplies the causal history behind the later observation, while appearance continuity is handled separately by memory. The governing rules may also be counterfactual. An instruction can alter a force, physical parameter, relation, or behavior mechanism and request the resulting evolution. A ball specified to accelerate upward should follow that configured rule, rather than default to ordinary downward gravity. Counterfactual fidelity means consistency with the requested world configuration; physical factuality tasks instead test the applicable ordinary mechanisms. This explicit separation allows interventions to change the process producing the video, not merely its textual description.

\subsection{Semantic-Guided World Rendering}
\label{sec:world_renderer}

\paragraph{Semantic observations of executed dynamics.}
Building detailed materials, lighting, and assets for every engine scene is costly and still leaves a synthetic-to-real appearance gap. \APIWorld instead uses the engine to determine world evolution and a generative video model to realize its visual appearance. At sampled time $\tau$ during interaction $n$, the observation camera and rendered semantic rollout is
\begin{equation}
 C_n(\tau)=\bigl(K_n(\tau),T_n(\tau)\bigr),\qquad
 S_n(\tau)=\Render\bigl(W_n(\tau),C_n(\tau)\bigr).
 \label{eq:world_semantic_observation}
\end{equation}
$K_n$ specifies camera intrinsics and $T_n$ specifies camera pose, including position and orientation. Sampling at $\{\tau_l\}_{l=1}^{L}$ gives the ordered semantic rollout $S_n$ in Eq.~\eqref{eq:semrollout}. Camera motion changes the projection of the maintained world, not the underlying identities or rules.

Semantic observations encode \emph{category-level labels}, not instance masks. Entities in the same category share a label even when their persistent identities and histories differ. The rollout preserves visible layout, occlusion relationships, and temporal motion, but does not itself uniquely name every object. Instance identity remains separately available in the engine. Consequently, correspondence between a reference appearance and a semantic region must be established using engine information and the rendering prompt, rather than assuming that category labels are unique entity IDs.

\paragraph{Conditioning pathways.}
The renderer is a pretrained reference-conditioned video diffusion backbone with an added semantic ControlNet branch \cite{zhang2023controlnet}. In Eq.~\eqref{eq:api_render}, the semantic rollout $S_n$ enters through ControlNet as spatial and temporal control. Object references $T_n$ and background references $B_n$ enter through the backbone's original reference-conditioning pathway. The rendering prompt $r_n$ enters through text conditioning. Semantic control specifies the projected event structure; references supply accumulated appearance evidence; text describes the intended visual realization and resolves reference correspondence.

The agent generates and refines $r_n$ from the current world evolution and retrieved references. It describes the target scene and associates references with their entities through categories, positions, and actions. This is especially important when several objects share a semantic category: their engine-grounded positions and behavior help distinguish which appearance should follow which motion. References are not substitutes for executed trajectories, and the prompt does not replace the semantic rollout. The pathways address different ambiguities in translating a coarse executable scene into recognizable video.

\paragraph{Renderer adaptation.}
Adaptation trains only the added ControlNet parameters $\phi$, keeping the pretrained backbone parameters $\theta$ and all other model parameters frozen. Approximately 200,000 semantic-to-real video pairs are constructed from SpatialVID and Sekai, covering static and dynamic scenes. Qwen3-VL-32B-Instruct generates accompanying prompts in the renderer's reference-conditioned prompt format. Training uses 124-frame clips at $832\times480$ resolution and a learning rate of $1\times10^{-5}$. These settings adapt semantic guidance while retaining the pretrained model's visual and reference-conditioning capabilities; they do not imply joint retraining of the complete generator. These settings are specific to \APIWorld's renderer, not \HDVideo's native audiovisual training.

The resulting decomposition transfers responsibility for specified dynamics to executable evolution while retaining learned visual synthesis. Nevertheless, the generated observations must actually depict the programmed interactions, motion, and consequences. A valid simulation whose collision disappears during rendering is not a successful world rollout. Structural conditioning makes the executed event available to the generator, but end-to-end fidelity still requires its correct visual realization.

\subsection{World Memory across Interaction Rounds}
\label{sec:world_memory}

\paragraph{Executable persistence versus visual memory.}
The engine retains entity IDs, geometry, states, physical properties, and behaviors. These records determine what the world contains and how it evolves; they do not fully specify how a generative renderer has depicted it. Independent video generations can change an object's appearance or a revisited background despite an unchanged executable configuration. World Memory therefore stores selected visual observations tied to engine identity and camera coverage:
\begin{equation}
 M_n=\bigl(M_n^{\mathrm{obj}},M_n^{\mathrm{bg}}\bigr).
 \label{eq:world_memory_components}
\end{equation}
Object memory stores appearance references indexed by persistent entity IDs, together with records of appearance and visible-state changes. Background memory stores historical generated frames, their camera parameters, and generation times. Engine metadata maintains authoritative executable state, while visual references help preserve a compatible depiction across rounds.

\paragraph{Entity-grounded foreground updates.}
After generating $V_n$, engine-provided object positions and IDs guide segmentation of objects in the synthesized frames. The extracted observations are associated with the corresponding persistent entities, producing an observation set $O_{n,i}$ for entity $i$. Thus the association uses generated-frame segmentation together with engine location and identity; it is not obtained by treating category-level semantic labels as instance masks. The update can be written consistently with the operators in Section~\ref{sec:formulation} as
\begin{equation}
 M_{n,i}^{\mathrm{obj}}
 =\operatorname{Select}\!\left(M_{n-1,i}^{\mathrm{obj}}\cup O_{n,i}\right).
 \label{eq:world_object_selection}
\end{equation}
Selection is an active compatibility operation, not unrestricted accumulation of crops. The agent uses recorded changes to discard references that no longer match the entity's appearance or visible state. Among compatible observations it retains at most four reference images per entity, prioritizing clear views with limited occlusion and complementary viewing directions. The bound keeps the reference set compact; view diversity supplies appearance evidence that one redundant view cannot provide.

Compatibility filtering also prevents memory from enforcing an obsolete state. If an instructed change alters an entity's visible condition, old references should not undo that change during the next generation. The retained images are evidence of the entity's current compatible appearance, rather than an immutable template. This is the essential difference between identity preservation and freezing every visible attribute.

\paragraph{Foreground retrieval for an upcoming rollout.}
Before generating $V_{n+1}$, the system identifies moving entities visible along the upcoming camera trajectory. The agent retrieves their appearance references by persistent ID and selects those relevant to the current interaction. Correspondence to objects in the semantic video is specified through the rendering prompt. Retrieval therefore depends on both executable identity and upcoming visibility: references are supplied for the entities whose appearances must accompany the planned observed motion, rather than blindly replaying every stored object image.

\paragraph{Camera-aware background retrieval.}
Background references address scene regions that recur under later viewpoints. Stored camera parameters are used to filter historical frames by field-of-view overlap with upcoming views. Among candidates covering similar regions, recent observations are favored so that references better reflect the current scene state. Representative frames are then selected from groups of consecutive candidates to reduce redundancy. The resulting set $B_{n+1}$ supplies background appearance context without filling conditioning capacity with near-duplicate frames.

This retrieval combines geometric coverage, temporal relevance, and representative selection. An old frame may be visually detailed but irrelevant to the next viewpoint; several recent consecutive frames may cover the same region without adding useful context. Camera-overlap filtering addresses the former issue, and grouped selection addresses the latter. It does not replace engine state with a historical image or assume that all previously observed regions remain unchanged.

World Memory begins empty, so the first video is generated without historical object or background references. After each interaction, entity-linked observations are updated and generated frames are stored with camera parameters and times. Later rounds reuse selected compatible evidence alongside the current semantic rollout. Executable persistence sustains physical consequences; visual memory sustains recognizable appearances through which those consequences can be followed.

\subsection{API World Bench}
\label{sec:api_bench}

\subsubsection{Overview and Task Design}

\APIBench tests instruction-driven world evolution rather than visual plausibility alone. It comprises 38 task families and 1,064 evaluation episodes across seven scored categories: Spatial Understanding (SU), Temporal Control (TC), Physical Factuality (PF), Causal Reasoning (CR), Planning (PL), Cross-View Consistency (CC), and Counterfactual Prediction (CP). Families contain diverse laboratory and everyday-object scenes with multiple instruction variants. Table~\ref{tab:api_bench_categories} summarizes the seven categories and representative task situations.

\begin{table}[t]
\centering
\small
\setlength{\tabcolsep}{4pt}
\renewcommand{\arraystretch}{1.15}
\caption{The seven scored categories of \APIBench, with their behavioral requirements and representative task situations. Physical-quantity control is included in task coverage.}
\label{tab:api_bench_categories}
\begin{tabular}{@{}p{0.25\linewidth}p{0.29\linewidth}p{0.39\linewidth}@{}}
\toprule
Category & Behavioral requirement & Short representative example\\
\midrule
Spatial Understanding (SU) & Correct locations, distances, and geometric relations & Place one block one square above another; maintain a specified relative distance.\\
Temporal Control (TC) & Event order, delays, and duration & Keep an object stationary for a specified interval before an interaction.\\
Physical Factuality (PF) & Appropriate motion, contact, and support & Release an object and depict its drop and rebound.\\
Causal Reasoning (CR) & Consequences of an intervention & Remove a beam's support; propagate a collision's consequences.\\
Planning (PL) & Intermediate requirements and final goal & Complete sequential interactions in a key--gate planning task.\\
Cross-View Consistency (CC) & Consistent state across changed observations & Return the camera to a person and chair after their movement leaves view.\\
Counterfactual Prediction (CP) & Evolution under modified conditions or rules & Release a ball under specified upward acceleration instead of ordinary gravity.\\
\bottomrule
\end{tabular}
\end{table}

Three design principles make these tasks diagnostic. \emph{Controlled variation} changes requested actions or parameters while holding the initial image fixed. Differences between variants can therefore be interpreted against the same visible starting condition. \emph{Process-level evaluation} checks the actions leading to the final state, including prerequisites, order, and timing. Reaching a requested endpoint by omitting a necessary intermediate interaction is insufficient. \emph{Observable outcomes} requires consequences measurable from the generated video; quantitative tasks include visible spatial references and explicit temporal constraints.

Coverage includes adjacency and ordered placement, delayed events, drop-and-rebound dynamics, collision consequences, constrained sequential interactions, and changed physical conditions. Physical-quantity control further tests whether modifying mass or applied force produces corresponding changes in motion, and whether specified velocity or acceleration is reflected in the rollout.

\begin{table*}[!t]
	\centering
	\caption{Comparison of benchmarks. Spatial: spatial relations and geometric constraints; Time: specified event times, durations, and delays; Phys. Fact.: physical factuality; Phys. Quant.: responses to specified physical quantities; Causal: consequences of interventions; Counterf.: evolution under modified conditions or rules; Plan.: goal-directed planning under constraints. A checkmark indicates dedicated tasks or metrics for a dimension; a cross indicates no explicit evaluation.}
	\label{tab:bench_comparison}
	\begingroup
	\setlength{\tabcolsep}{3pt}
	\renewcommand{\arraystretch}{1.12}
	\begin{tabular*}{\linewidth}{@{\extracolsep{\fill}}lccccccc@{}}
		\toprule
		Benchmark & Spatial & Time & Phys. Fact. & Phys. Quant. & Causal & Counterf. & Plan. \\
		\midrule
		TiViBench~\cite{chen2025tivibench} & $\checkmark$ & $\times$ & $\times$ & $\times$ & $\times$ & $\times$ & $\checkmark$ \\
		WorldModelBench~\cite{li2026worldmodelbench} & $\times$ & $\times$ & $\checkmark$ & $\times$ & $\times$ & $\times$ & $\times$ \\
		Physics-IQ~\cite{motamed2026generative} & $\times$ & $\times$ & $\checkmark$ & $\times$ & $\checkmark$ & $\times$ & $\times$ \\
		What-If World~\cite{cai2026if} & $\checkmark$ & $\times$ & $\checkmark$ & $\times$ & $\checkmark$ & $\checkmark$ & $\times$ \\
		UI2V-Bench~\cite{zhang2025ui2v} & $\checkmark$ & $\times$ & $\checkmark$ & $\times$ & $\checkmark$ & $\times$ & $\times$ \\
		TC-Bench~\cite{feng2024tc} & $\checkmark$ & $\times$ & $\times$ & $\times$ & $\times$ & $\times$ & $\times$ \\
		VBench++~\cite{huang2025vbench++} & $\checkmark$ & $\times$ & $\times$ & $\times$ & $\times$ & $\times$ & $\times$ \\
		PhyWorldBench~\cite{gu2026phyworldbench} & $\times$ & $\times$ & $\checkmark$ & $\times$ & $\times$ & $\checkmark$ & $\times$ \\
		Morpheus~\cite{tragoudaras2025evaluating} & $\times$ & $\times$ & $\checkmark$ & $\times$ & $\times$ & $\times$ & $\times$ \\
		WorldScore~\cite{duan2025worldscore} & $\checkmark$ & $\times$ & $\times$ & $\times$ & $\times$ & $\times$ & $\times$ \\
		MechVerse~\cite{jain2026mechverse} & $\checkmark$ & $\times$ & $\checkmark$ & $\times$ & $\checkmark$ & $\times$ & $\times$ \\
		\midrule
		\textbf{API World Bench} & $\checkmark$ & $\checkmark$ & $\checkmark$ & $\checkmark$ & $\checkmark$ & $\checkmark$ & $\checkmark$ \\
		\bottomrule
	\end{tabular*}
	\endgroup
\end{table*}

\subsubsection{Agentic Scene and Episode Construction}

Benchmark scenes are constructed in Blender with the task objects, interaction mechanisms, and visible geometric references. Preview videos validate feasibility and the required interactions before visual initialization is finalized. This stage establishes an executable scenario in which the requested behavior can occur and its consequences can be observed, rather than relying on an unconstrained image prompt to define a measurement task.

A generative image model converts the initial rendered frame into a realistic image. The result is checked for consistency in object identities, dimensions, spatial relations, occlusions, and camera viewpoint. These checks preserve the geometry and visibility needed for evaluation: realism should not change the relationships defining the task or obscure its reference information. Each episode pairs the checked image with a language instruction specifying actions and constraints. Multiple instruction variants can share that fixed initialization, while scene diversity broadens the objects and settings within a family.

Compared systems receive the initial image and instruction to generate the requested continuous evolution. \APIWorld realizes the task through agent-generated code, engine execution, and rendering; video-only systems use their generation interfaces. Common task inputs support behavioral comparison without implying identical architectures or computational resources. The reported quantitative comparison appears in Section~\ref{sec:evaluation}.

\subsubsection{Semantic Verification and Quantitative Evaluation}
\label{sec:benchmark_eval}

For each episode, evaluation uses the initial condition, instruction, and generated video. A vision--language evaluator verifies required objects, actions, relations, interaction conditions, and state changes throughout the rollout. This process checks whether the intended event actually occurs, not only whether the last frame resembles the goal. Temporal and prerequisite-sensitive tasks require the appropriate sequence: an outcome without its required preceding action cannot establish correct execution.


Segmentation and tracking recover object configurations, trajectories, and motion from generated frames. First-frame calibration supplies spatial references, while original video timestamps support event-time and duration measurements. Preserving those timestamps avoids treating frame order alone as elapsed time. Selected physical tasks compare matched variants to assess whether changing a specified parameter produces the corresponding dynamical response. Thus evaluation can test both an individual rollout's constraints and responsiveness across controlled conditions.

Numerical errors are converted to scores in $[0,100]$ using task-specific tolerances and combined with semantic checks. The protocol does not prescribe one universal error-to-score curve for every task. Aggregation first averages episode scores within each family, then averages family scores within each category, and finally weights the seven categories equally.

\subsubsection{Comparison with Existing Benchmarks}

Table~\ref{tab:bench_comparison} compares our benchmark with existing benchmarks for evaluating world modeling and video generation. We categorize the evaluation dimensions into seven aspects: spatial reasoning, temporal reasoning, physical factuality, physical quantities, causal reasoning, counterfactual reasoning, and planning. While existing benchmarks typically focus on individual aspects of these capabilities, our benchmark provides a more comprehensive evaluation that jointly considers physical dynamics, causal interactions, counterfactual evolution, and goal-directed planning. In particular, it includes dedicated tasks for evaluating physical quantities and counterfactual scenarios, which are less explicitly covered by existing benchmarks. 
For example, Physics-IQ~\cite{motamed2026generative} evaluates physical prediction by measuring the agreement between generated videos and real-world recordings of physical experiments. By contrast, our benchmark further introduces dedicated tasks for physical quantity control, requiring  models to generate and predict outcomes under explicitly specified values of physical parameters, such as velocity, acceleration, force, or duration.
This evaluation provides a direct test of whether a model can translate quantitative physical specifications into corresponding world dynamics, going beyond qualitative judgments of physical plausibility. This broader coverage enables a more systematic assessment of whether video models can not only generate visually plausible content, but also reason about and predict the evolution of a dynamic world. We hope this benchmark can encourage future research toward more precise and controllable world modeling.

\section{Evaluation: Evidence for Physical and Causal Intelligence}
\label{sec:evaluation}

\begin{table}[!tbp]
\centering
\small
\caption{VBench text-to-video results for the top ten entries in the November, 2026 \cite{vbenchleaderboard2026}. All sixteen individual dimensions are shown in two stacked blocks, with Total Score in the upper block only. Scores are displayed percentages; higher is better. Both blocks use the same ranking.}
\label{tab:vbench_results}
\footnotesize
\setlength{\tabcolsep}{2.4pt}
\renewcommand{\arraystretch}{1.15}
\begin{tabular*}{\linewidth}{@{\extracolsep{\fill}}rlr|rrrrrrr@{}}
\toprule
Rank & Model & Total & SC & BC & TF & MS & DD & AQ & IQ\\
\midrule
\textbf{1} & \textbf{HiDream-O1-Video} & \textbf{89.74} & \textbf{99.30} & \textbf{99.07} & \textbf{99.59} & \textbf{99.30} & \textbf{80.09} & \textbf{72.19} & \textbf{73.73}\\
2 & Vivy-R-Vision-3B & 89.69 & 99.22 & 98.98 & 99.58 & 99.26 & 80.80 & 72.05 & 73.58\\
3 & IPOW & 88.26 & 97.31 & 97.67 & 99.76 & 97.94 & 95.56 & 67.42 & 68.86\\
4 & Vidu Q1 & 87.41 & 95.80 & 97.11 & 99.34 & 98.47 & 91.85 & 67.32 & 69.07\\
5 & IPOC & 86.57 & 96.60 & 97.57 & 99.78 & 97.60 & 93.06 & 65.22 & 69.02\\
6 & JT3.5 & 86.47 & 95.11 & 96.47 & 97.83 & 98.64 & 99.72 & 65.97 & 70.09\\
7 & Wan2.1 & 86.22 & 96.62 & 97.58 & 99.38 & 97.42 & 94.26 & 63.45 & 69.63\\
8 & IPOC & 85.71 & 96.68 & 97.21 & 99.11 & 97.12 & 92.59 & 64.11 & 68.43\\
9 & MiracleVision V5 & 85.23 & 97.32 & 96.35 & 98.62 & 99.02 & 93.52 & 65.28 & 65.67\\
10 & Veo 3 & 85.06 & 97.36 & 96.89 & 99.30 & 99.16 & 72.43 & 63.81 & 68.23\\
\bottomrule
\end{tabular*}
\par\medskip
\begin{tabular*}{\linewidth}{@{\extracolsep{\fill}}rl|rrrrrrrrr@{}}
\toprule
Rank & Model & OC & MO & HA & CL & SR & SN & AS & TS & OVC\\
\midrule
\textbf{1} & \textbf{HiDream-O1-Video} & \textbf{99.56} & \textbf{97.04} & \textbf{100.00} & \textbf{94.64} & \textbf{98.06} & \textbf{67.00} & \textbf{27.14} & \textbf{29.03} & \textbf{26.68}\\
2 & Vivy-R-Vision-3B & 99.42 & 96.95 & 99.60 & 95.10 & 97.95 & 67.40 & 27.02 & 28.96 & 26.82\\
3 & IPOW & 97.43 & 95.96 & 97.00 & 97.15 & 97.80 & 76.32 & 23.60 & 27.59 & 26.77\\
4 & Vidu Q1 & 97.40 & 93.89 & 99.60 & 99.04 & 93.74 & 67.41 & 22.37 & 26.46 & 27.24\\
5 & IPOC & 92.41 & 87.25 & 98.00 & 86.79 & 95.46 & 61.45 & 24.01 & 25.87 & 26.85\\
6 & JT3.5 & 96.34 & 81.51 & 97.40 & 92.79 & 83.67 & 59.45 & 24.98 & 26.14 & 27.09\\
7 & Wan2.1 & 96.64 & 86.59 & 99.20 & 94.39 & 85.70 & 61.24 & 21.59 & 26.18 & 27.49\\
8 & IPOC & 94.14 & 85.73 & 99.40 & 88.64 & 90.55 & 54.01 & 24.59 & 25.79 & 27.56\\
9 & MiracleVision V5 & 93.04 & 81.60 & 98.00 & 89.92 & 76.22 & 46.80 & 21.72 & 25.16 & 26.94\\
10 & Veo 3 & 93.89 & 82.20 & 99.40 & 82.48 & 84.26 & 57.43 & 23.55 & 25.97 & 27.88\\
\bottomrule
\end{tabular*}
\par\medskip
\begin{minipage}{\linewidth}
\scriptsize
SC: subject consistency; BC: background consistency; TF: temporal flickering; MS: motion smoothness; DD: dynamic degree; AQ: aesthetic quality; IQ: imaging quality; OC: object class; MO: multiple objects; HA: human action; CL: color; SR: spatial relationship; SN: scene; AS: appearance style; TS: temporal style; OVC: overall consistency.
\end{minipage}
\end{table}

Evaluating physical and causal intelligence requires testing whether generated dynamics follow the applicable rules and whether changed conditions produce the appropriate consequences. Both \HDVideo and \APIWorld target these capabilities, through native learned audiovisual coordination and agentic, programmable, interactive executable grounding respectively. We evaluate general video quality and three increasingly demanding behavioral questions: are individual interactions coherent, are instructed interventions executed faithfully, and do their consequences persist across observations? 
VBench evaluates general video quality, while the Artificial Analysis Arena supplies human-preference rankings for video generation. \APIBench provides controlled measurements of instructed evolution and changed conditions for both video-generation systems and the executable world-modeling system.

\subsection{HiDream-O1-Video on VBench}

VBench evaluates visual quality and semantic alignment across sixteen dimensions \cite{vbenchleaderboard2026,huang2024vbench}. Its protocol complements \APIBench's tests of controlled physical, causal, and counterfactual behavior. Total Score combines normalized Quality and Semantic aggregates with weights 0.8 and 0.2; the displayed raw dimension scores cannot simply be averaged to recover it.

In the November, 2026, \HDVideo ranks first among 74 leaderboard entries with a Total Score of 89.74, a Quality Score of 89.43 (see Table~\ref{tab:vbench_results} for the top ten entries). The table presents Total Score in its upper block and all sixteen dimensions across both blocks. \HDVideo scores 99.30 in subject consistency, 99.07 in background consistency, 99.30 in motion smoothness, and 98.06 in spatial relationship. These results support high-quality event depiction, but consistency within a video is not equivalent to persistent state under intervention. The \APIBench evaluation below supplies the complementary behavioral test.

\subsection{HiDream-O1-Video on the Artificial Analysis Video Arena}
\label{sec:aa_video_arena}

\begin{figure}[p]
\centering
\includegraphics[width=0.60\linewidth,height=0.83\textheight,keepaspectratio]{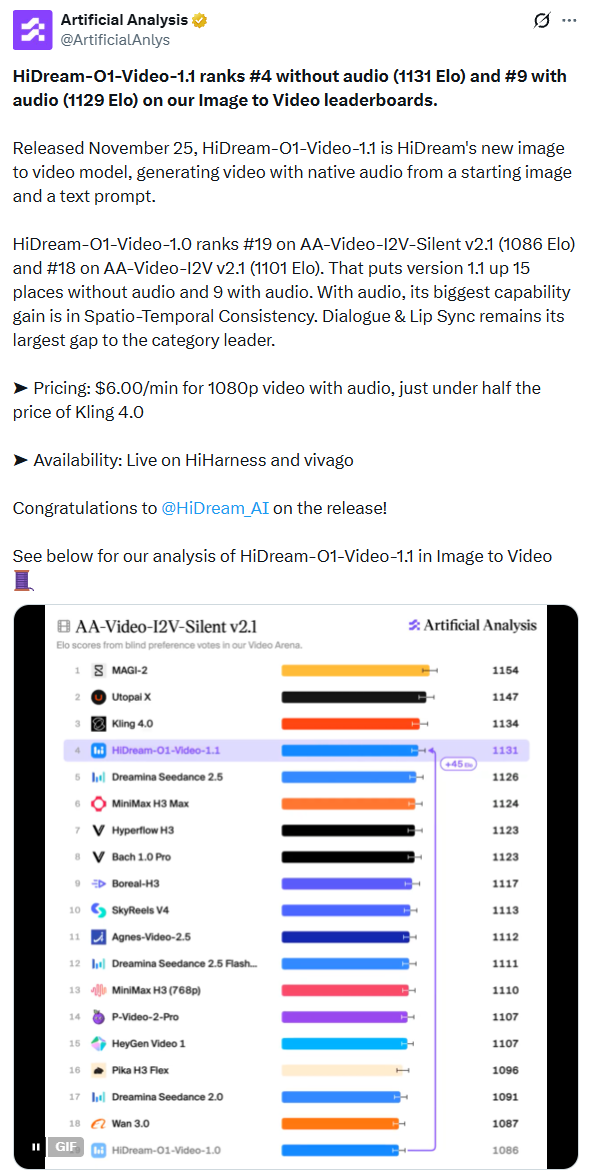}
\caption{Artificial Analysis's announcement dated 8 December 2026. HiDream-O1-Video-1.1 ranks fourth without audio (1131 Elo) and ninth with audio (1129 Elo) on the corresponding \href{https://artificialanalysis.ai/video/leaderboard/image-to-video?audio-output=false}{image-to-video leaderboard}.}
\label{fig:aa_video_arena}
\end{figure}

Artificial Analysis evaluates image-to-video generation through blind pairwise human-preference comparisons and reports Elo-based rankings.
In its announcement dated 8 December 2026 (see Figure~\ref{fig:aa_video_arena}), HiDream-O1-Video-1.1 ranks fourth on AA-Video-I2V-Silent v2.1 (without audio), with an Elo score of 1131.
It ranks ninth on AA-Video-I2V v2.1 (with audio), with an Elo score of 1129. These human-preference results complement VBench's visual-quality measurements and \APIBench's controlled behavioral evaluation.

\subsection{HiDream-O1-Video and HiDream-A1 on API World Bench}
The benchmark's task design, agentic construction, and measurement protocol are developed in Sections~\ref{sec:api_bench} and \ref{sec:benchmark_eval}. We evaluate both families and the listed comparators on its 1,064 episodes across SU, TC, PF, CR, PL, CC, and CP. Each system receives the same initial image and instruction.

\begin{table}[t]
\centering
\small
\setlength{\tabcolsep}{3.8pt}
\caption{API World Bench scores across seven physical and causal task categories. Scores are in $[0,100]$; higher is better.}
\label{tab:api_results}
\begin{tabular}{l|rrrrrrrr}
\toprule
Model & SU & TC & PF & CR & PL & CC & CP & Overall\\
\midrule
\multicolumn{9}{l}{\textit{Proprietary Models}}\\
Veo 3.1 & 52.5 & 33.8 & 45.6 & 41.9 & 7.2 & 19.4 & 42.7 & 34.7\\
Kling 4.0 & 71.6 & 56.2 & 52.8 & 64.5 & 36.7 & 46.6 & 51.6 & 54.3\\
Wan 3.0 & 66.8 & 56.6 & 51.1 & 61.2 & 45.5 & 44.0 & 59.6 & 55.0\\
Seedance 2.5 & 64.9 & 62.6 & 53.1 & 64.4 & 40.0 & 48.0 & 56.4 & 55.6\\
\textbf{HiDream-O1-Video} & \textbf{78.5} & \textbf{54.2} & \textbf{57.7} & \textbf{74.9} & \textbf{51.7} & \textbf{52.9} & \textbf{66.8} & \textbf{62.4}\\
\midrule
\multicolumn{9}{l}{\textit{Open-source Models}}\\
HunyuanVideo-13B & 14.2 & 12.7 & 9.7 & 7.5 & 2.7 & 4.6 & 20.1 & 10.2\\
LTX-Video & 16.6 & 15.2 & 22.6 & 12.1 & 2.7 & 2.1 & 19.5 & 13.0\\
Wan2.2-14B & 42.1 & 35.8 & 31.9 & 42.5 & 13.5 & 18.9 & 24.8 & 30.0\\
MiniMax-H3 & 60.3 & 51.4 & 47.5 & 61.8 & 40.6 & 41.4 & 54.6 & 51.1\\
\midrule
\textbf{HiDream-API-World} & \textbf{85.0} & \textbf{87.8} & \textbf{87.4} & \textbf{90.2} & \textbf{72.2} & \textbf{72.5} & \textbf{84.0} & \textbf{82.7}\\
\bottomrule
\end{tabular}
\end{table}

\HDVideo achieves an overall score of 62.4, the highest among the pure video-generation systems listed in Table~\ref{tab:api_results}. It exceeds Seedance 2.5's 55.6 by 6.8 score points. \HDVideo also has the highest Spatial Understanding, Physical Factuality, Causal Reasoning, and Planning scores among these listed video-only systems. Best overall does not mean best in every category: its Temporal Control score of 54.2 is below Seedance 2.5's 62.6.

\APIWorld achieves an overall score of 82.7, 20.3 score points above \HDVideo's 62.4 under this common benchmark protocol. The corresponding gaps are 29.7 points in Physical Factuality (87.4 versus 57.7), 15.3 points in Causal Reasoning (90.2 versus 74.9), and 19.6 points in Cross-View Consistency (72.5 versus 52.9). \APIWorld leads every scored category in this listed comparison.

The pattern supports learned physical and causal behavior in native video generation while showing a substantial remaining gap to executable grounding. In our \APIWorld, semantic rollouts constrain spatial and temporal structure, while engine execution supplies interaction outcomes. Mechanistic accountability spans instruction interpretation, generated code, engine evolution, semantic control, and rendered observations; failure at any link can undermine fidelity. Planning and cross-view consistency remain \APIWorld's lowest-scoring categories, at 72.2 and 72.5 respectively, showing unresolved multi-step and cross-view difficulties despite explicit world state.

\subsection{HiDream-A1 on Physics-IQ Verified}
To assess the physical accuracy of video generation, we conduct experiments on the Physics-IQ Verified benchmark, which measures the ability of video generation models to produce physically plausible content across various domains, including solid mechanics, optics, thermodynamics, magnetism, and fluid mechanics. For each test case, the benchmark provides two reference videos depicting the same physical scenario under identical initial conditions. The evaluation compares the deviation of a generated video from a ground-truth sample against the natural variation observed between the two reference videos. A generation is considered to exhibit a physical inconsistency when its deviation exceeds the variation between the ground-truth samples. Consequently, the reported scores quantify errors beyond the inherent physical variability of the reference data. In our experiments, we focus on the image-to-video generation setting, where the model receives the initial frame of a video along with a textual description of the corresponding physical scenario as input.

\begin{table}[!tbp]
	\caption{Physics-IQ Verified image-to-video results. The ranked rows reproduce the official leaderboard for this track~\cite{physiqLeaderboard}. BoN denotes best-of-$N$ selection, with $N=8$ for BoN-8. Higher is better and 100
is the maximum possible score.}
	\label{tab:physics_iq}
	\centering
	\footnotesize
	\begin{tabular*}{\columnwidth}{@{\extracolsep{\fill}}rlr@{}}
		\toprule
		Rank & Model / Configuration & Verified Score $\uparrow$ \\
		\midrule
        1 & \textbf{HiDream-A1 + \textit{BoN-8}} & $\mathbf{57.29}$ \\
        2 & \textbf{HiDream-A1} & $\mathbf{56.09 \pm 0.44}$ \\
		3 & Cosmos 3 Super (Astra) + \textit{BoN-8}~\cite{cosmos2026upsampling,wmreward2026} & $55.10$ \\
		4 & FLUX 3 [large] + \textit{BoN-8}~\cite{flux3physiq} & $54.70 \pm 0.41$ \\
		5 & Odyssey-3 Pro + \textit{BoN-8}~\cite{odyssey2026physiq} & $54.69$ \\
		6 & Odyssey-3 + \textit{BoN-8}~\cite{odyssey2026physiq} & $52.83$ \\
		7 & FLUX 3 [large] ~\cite{flux3physiq} & $51.11 \pm 0.44$ \\
		8 & Odyssey-3 Pro ~\cite{odyssey2026physiq} & $49.99 \pm 0.42$ \\
		9 & Cosmos 3 Nano (Astra) + \textit{BoN-8}~\cite{cosmos2026upsampling,wmreward2026} & $49.54$ \\
		10 & Odyssey-3 ~\cite{odyssey2026physiq} & $48.83 \pm 0.78$ \\
		11 & Cosmos 3 Super (Astra)~\cite{cosmos2026upsampling} & $48.62 \pm 0.46$ \\
		12 & Physis-Lang (Cosmos3 Super)~\cite{lu2026physislang} & $48.23 \pm 1.43$ \\
		13 & Physical Registry + PRS + \textit{BoN-4}~\cite{physicalRegistry2026i2v} & $46.08$ \\
		14 & Cosmos 3 Nano (Astra)~\cite{cosmos2026upsampling} & $45.84 \pm 1.09$ \\
		15 & StrucPhysVideo-TI2V~\cite{awomo2026strucphysvideo} & $45.50 \pm 0.40$ \\
		16 & Physical Registry~\cite{physicalRegistry2026i2v} & $44.00 \pm 0.60$ \\
		17 & Physis-Lang (Cosmos3 Nano)~\cite{lu2026physislang} & $43.29 \pm 1.52$ \\
		18 & Cosmos3 Super~\cite{nvidia2026cosmos3super} & $42.68 \pm 0.76$ \\
		19 & Seedance 2.5~\cite{seedance} & $42.43 \pm 0.76$ \\
		20 & Odyssey-3 ~\cite{odyssey2026physiq} & $40.99 \pm 0.84$ \\
		21 & MiniMax H3 ~\cite{minimax2026h3} & $39.79 \pm 0.35$ \\
		22 & Cosmos3 Nano~\cite{nvidia2026cosmos3nano} & $37.25 \pm 0.89$ \\
		23 & MiniMax H3 Max~\cite{fal2026h3max} & $36.21 \pm 0.67$ \\
		24 & Gemini Omni 1.1 Flash~\cite{google2026omni11flash} & $35.34 \pm 0.44$ \\
		25 & Grok Imagine Video~\cite{xai2026grokimaginevideo} & $34.80 \pm 0.60$ \\
		26 & Hunyuan Video 1.5~\cite{wu2025hunyuanvideo15} & $33.40 \pm 0.80$ \\
		27 & Gemini Omni Flash~\cite{google2026omniflash} & $33.36 \pm 0.19$ \\
		28 & Cosmos3-Edge~\cite{nvidia2026cosmos3edge} & $32.74 \pm 1.05$ \\
		29 & Wan 2.2 14B~\cite{wan22video} & $32.20 \pm 0.60$ \\
		30 & Veo 3.1 Lite~\cite{veo3} & $31.83 \pm 0.32$ \\
		31 & CogVideoX-5B~\cite{yang2025cogvideox} & $31.75 \pm 1.47$ \\
		32 & Kandinsky-WM 1.0~\cite{kandinsky2026wm} & $30.83 \pm 0.86$ \\
		33 & Veo 3.1 Fast~\cite{veo3} & $29.96 \pm 0.53$ \\
		34 & Wan 2.2 5B~\cite{wan22video} & $27.71 \pm 0.91$ \\
		35 & Sora 2~\cite{openai2025sora2} & $26.50 \pm 0.80$ \\
		36 & P-Video~\cite{pruna2026pvideo} & $25.30 \pm 1.80$ \\
		\bottomrule
	\end{tabular*}
\end{table}

On Physics-IQ Verified, API World Model achieves $56.09 \pm 0.44$, 4.98 points above the highest single-generation score (FLUX 3 [large]) reported in the official image-to-video leaderboard snapshot (Table~\ref{tab:physics_iq}). That entry combines Cosmos3-Super with prompt upsampling and best-of-eight selection.
The semantic rollout encodes the object trajectories and interaction times computed by the physics engine, guiding the renderer throughout video generation.
The results across both benchmarks suggest that this guidance helps the model satisfy user-specified physical constraints on API World Bench and predict the motion observed in real-world experiments on Physics-IQ Verified.

\begin{figure}[p]
\centering
\includegraphics[width=1\linewidth]{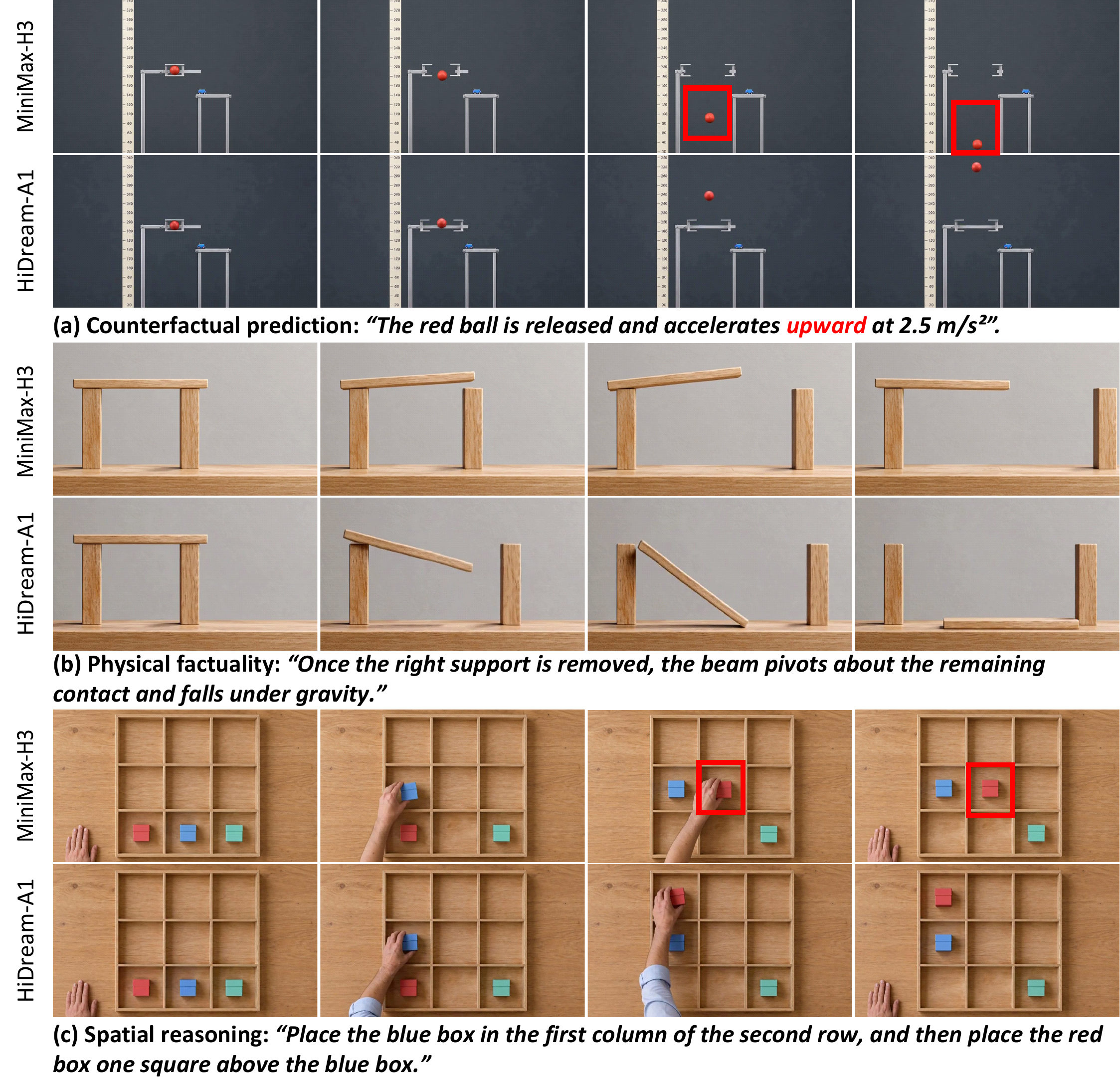}
\caption{MiniMax-H3 versus HiDream-A1 on (a) specified counterfactual upward acceleration of $2.5\,\mathrm{m/s^2}$, (b) beam pivoting and falling after right-support removal, and (c) ordered blue/red block placement.}
\label{fig:source_qualitative}
\end{figure}

\subsection{Qualitative Interventions and Specified Consequences}

Figure~\ref{fig:source_qualitative} compares the MiniMax-H3 with \APIWorld in three stacked paired sequences. In the counterfactual task, a released red ball is instructed to accelerate upward at $2.5\,\mathrm{m/s^2}$: \APIWorld follows this specified rule, whereas the baseline depicts a falling trajectory. This is evidence of adherence to a counterfactual instruction, not a claim that upward acceleration describes ordinary gravity. In the support-removal task, removing the right support causes the beam to pivot around its remaining contact and fall under gravity in the \APIWorld sequence; the baseline leaves it suspended. In the ordered placement task, the instruction places the blue block in the first column of the second row, then the red block one square above it. \APIWorld preserves that ordered spatial relation, while the baseline ends with the blocks incorrectly.

These qualitative comparisons connect physical and causal intelligence to the faithful execution of changed rules, removed supports, and ordered interventions. Together they illustrate the agentic, programmable world-modeling route: instructions become executable changes whose consequences constrain generated observations.

\begin{figure}[t]
\centering
\includegraphics[width=1\linewidth]{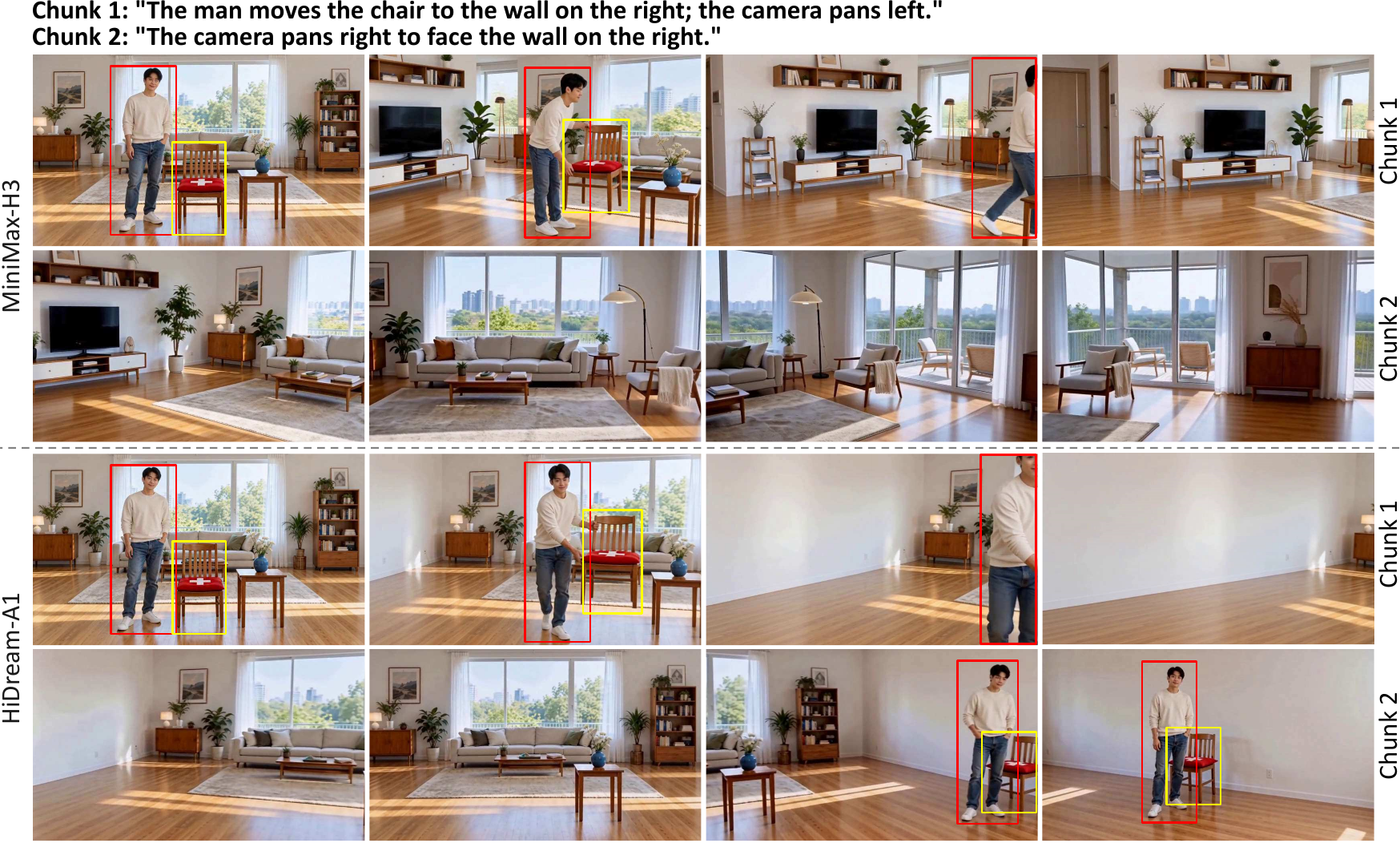}
\caption{MiniMax-H3 versus HiDream-A1 on chair evolution during an out-of-view interval. A person moves the chair toward the right-hand wall as the camera pans away; the returning camera reveals the changed state in the HiDream-A1 sequence.}
\label{fig:source_persistence}
\end{figure}

\subsection{Persistent Evolution and Causal Continuity}

Figure~\ref{fig:source_persistence} compares the MiniMax-H3 with \APIWorld on evolution beyond the current visual observation. The first instruction asks a person to move a chair toward the wall on the right while the camera pans left, taking the interaction out of view. A subsequent instruction returns the camera to the right-hand wall. The \APIWorld sequence reveals the changed person-and-chair configuration on return, consistent with movement continuing while the camera was looking away. This qualitative comparison illustrates causal continuity beyond the latest visible frame: world evolution need not stop when observation stops.

\begin{figure}[t]
\centering
\includegraphics[width=0.96\linewidth]{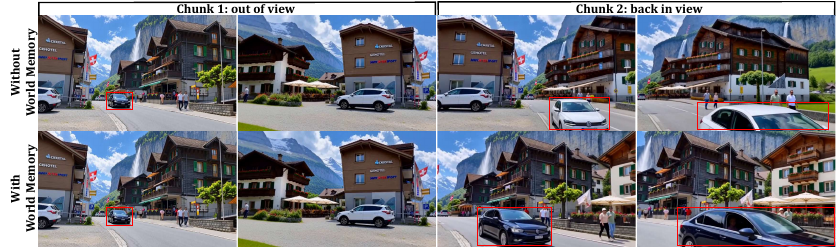}
\caption{Qualitative World Memory ablation with fixed world evolution and semantic control. The upper row omits historical appearance references; the lower row uses World Memory to preserve visual attributes across interactions.}
\label{fig:memory_ablation}
\end{figure}

A separate qualitative ablation removes object appearance and historical background references while retaining the initial input, engine state sequence, camera trajectory, and semantic control. Removing World Memory produces appearance inconsistencies; the full system better preserves visual attributes across interactions. Figure~\ref{fig:memory_ablation} shows this fixed-evolution comparison. Executable state supports structural persistence; World Memory supports perceptual persistence, keeping evolving entities recognizable rather than replacing physical evolution. This experiment establishes neither a numerical memory gain nor independent effects of the engine and semantic-control branch.

These examples bear on the persistent state and visual-memory mechanisms supporting the interactive loop: generated observations become references for later rounds rather than disconnected outputs. Together, video-quality evaluation, native event demonstrations, and \HDVideo's best overall API World Bench performance among the listed pure video-generation systems support progress in learned physical and causal behavior, with temporal, counterfactual, and especially cross-view limitations. The 20.3-point gap to \APIWorld motivates complementary explicit state and editable mechanisms; the persistence comparisons illustrate interactive continuity and visual memory. These findings link learned event coherence with executable, persistent modeling, without treating the benchmarks as interchangeable or attributing the entire gap to one architectural component.

\section{Conclusion}

This report presents \HDVideo and \APIWorld as complementary routes toward physical and causal intelligence: dynamics consistent with specified constraints and consequences faithful to actions and interventions. Native omnimodal generation strengthens learned event coherence through multi-level causal binding at the structure, distribution, and preference levels: event orchestration, audiovisual coordination under synchronized audiovisual supervision, and multimodal reward alignment. Agentic world modeling makes mechanisms programmable and consequences persistent, connecting executable evolution to semantic-conditioned diffusion rendering and entity-grounded memory. The evidence combines strong native fidelity and behavioral progress with a substantial remaining gap to explicit world grounding. Together, these routes extend video generation from convincing depiction toward controllable, continuing correspondence between intended actions, evolving world conditions, and observable outcomes.

\clearpage
\phantomsection
\addcontentsline{toc}{section}{References}
\bibliography{main}

\newpage
\appendix

\section*{Appendix}

\section{Contributions and Acknowledgments}

\definecolor{damaiblue}{RGB}{0, 0, 100}
\definecolor{damaigreen}{RGB}{0, 100, 0}
\definecolor{damaired}{RGB}{100, 0, 0}

Contributors are listed alphabetically by the last name: 

\begin{itemize}
    \item     
\textbf{Contributors: Hao Ai, Qi Cai, Jingwen Chen, Yang Chen, Chengmin Gao, Zijian Gong, Dong Li, Yehao Li, Chang Liu, Tao Mei, Yingwei Pan, Yi Peng, Zhaofan Qiu, Zhen Shen, Leilei Shi, Liwu Xu, Jing Wang, Shipeng Wang, Yimeng Wang, Ting Yao, Kai Yu, Yiheng Zhang, Rui Zheng}
\item 
\textbf{Corresponding Authors: Ting Yao (tiyao@hidream.ai) and Tao Mei (tmei@hidream.ai)}
\end{itemize}

\end{document}